\PassOptionsToPackage{unicode}{hyperref}
\PassOptionsToPackage{hyphens}{url}
\PassOptionsToPackage{dvipsnames,svgnames,x11names}{xcolor}
\documentclass[
  11pt,
]{article}
\usepackage{xcolor}
\usepackage[margin=1in]{geometry}
\usepackage{amsmath,amssymb}
\usepackage{iftex}
\ifPDFTeX
  \usepackage[T1]{fontenc}
  \usepackage[utf8]{inputenc}
  \usepackage{textcomp} % provide euro and other symbols
\else % if luatex or xetex
  \usepackage{unicode-math} % this also loads fontspec
  \defaultfontfeatures{Scale=MatchLowercase}
  \defaultfontfeatures[\rmfamily]{Ligatures=TeX,Scale=1}
\fi
\usepackage{lmodern}
\ifPDFTeX\else
\fi
\IfFileExists{upquote.sty}{\usepackage{upquote}}{}
\IfFileExists{microtype.sty}{% use microtype if available
  \usepackage[]{microtype}
  \UseMicrotypeSet[protrusion]{basicmath} % disable protrusion for tt fonts
}{}
\makeatletter
\@ifundefined{KOMAClassName}{% if non-KOMA class
  \IfFileExists{parskip.sty}{%
    \usepackage{parskip}
  }{% else
    \setlength{\parindent}{0pt}
    \setlength{\parskip}{6pt plus 2pt minus 1pt}}
}{% if KOMA class
  \KOMAoptions{parskip=half}}
\makeatother
\usepackage{longtable,booktabs,array}
\usepackage{calc} % for calculating minipage widths
\usepackage{etoolbox}
\makeatletter
\patchcmd\longtable{\par}{\if@noskipsec\mbox{}\fi\par}{}{}
\makeatother
\IfFileExists{footnotehyper.sty}{\usepackage{footnotehyper}}{\usepackage{footnote}}
\makesavenoteenv{longtable}
\usepackage{graphicx}
\makeatletter
\newsavebox\pandoc@box
\newcommand*\pandocbounded[1]{% scales image to fit in text height/width
  \sbox\pandoc@box{#1}%
  \Gscale@div\@tempa{\textheight}{\dimexpr\ht\pandoc@box+\dp\pandoc@box\relax}%
  \Gscale@div\@tempb{\linewidth}{\wd\pandoc@box}%
  \ifdim\@tempb\p@<\@tempa\p@\let\@tempa\@tempb\fi% select the smaller of both
  \ifdim\@tempa\p@<\p@\scalebox{\@tempa}{\usebox\pandoc@box}%
  \else\usebox{\pandoc@box}%
  \fi%
}
\def\fps@figure{htbp}
\makeatother
\NewDocumentCommand\citeproctext{}{}
\NewDocumentCommand\citeproc{mm}{%
  \begingroup\def\citeproctext{#2}\cite{#1}\endgroup}
\makeatletter
 \let\@cite@ofmt\@firstofone
 \def\@biblabel#1{}
 \def\@cite#1#2{{#1\if@tempswa , #2\fi}}
\makeatother
\newlength{\cslhangindent}
\newlength{\csllabelwidth}
\newenvironment{CSLReferences}[2] % #1 hanging-indent, #2 entry-spacing
 {\begin{list}{}{%
  \setlength{\itemindent}{0pt}
  \setlength{\leftmargin}{0pt}
  \setlength{\parsep}{0pt}
  \ifodd #1
   \setlength{\leftmargin}{\cslhangindent}
   \setlength{\itemindent}{-1\cslhangindent}
  \fi
  \setlength{\itemsep}{#2\baselineskip}}}
 {\end{list}}
\usepackage{calc}

\usepackage{bookmark}
\IfFileExists{xurl.sty}{\usepackage{xurl}}{} % add URL line breaks if available
\hypersetup{
  pdftitle={YOLOEZ: A Graphical Interface for Data Labeling{,} Training{,} and Inference with YOLO},
  colorlinks=true,
  linkcolor={blue},
  filecolor={Maroon},
  citecolor={blue},
  urlcolor={blue},
  pdfcreator={LaTeX via pandoc}}

\title{YOLOEZ: A Graphical Interface for Data Labeling, Training, and
Inference with YOLO}
\author{Michael Holm\textsuperscript{1} \quad Guang Lin\textsuperscript{1,2}\\[1.5ex]\small \textsuperscript{1}School of Mechanical Engineering, Purdue University, West Lafayette, IN, USA\\\small \textsuperscript{2}Department of Mathematics, Purdue University, West Lafayette, IN, USA\\[1.5ex]\footnotesize Software: \url{https://github.com/michaelholm6/YOLOEZ}, archived at \href{https://doi.org/10.5281/zenodo.23065708}{doi:10.5281/zenodo.23065708}.}
\date{December 2026}

\begin{document}
\maketitle

\section{Summary}\label{summary}

YOLOEZ is an open-source, cross-platform desktop application that
provides a complete, no-code pipeline for developing and deploying
YOLO11 (You Only Look Once)
(\citeproc{ref-Jocher_Ultralytics_YOLO_2023}{Jocher \& Qiu, 2024})
computer vision models. The application guides users through three
independent workflows, including dataset labeling, model training, and
inference. All functionality is exposed through a graphical interface
built with PyQt5 (\citeproc{ref-pyqt5}{Riverbank Computing, 2026}),
eliminating the need for command-line interaction or Python programming.
YOLOEZ supports both bounding-box object detection and polygon-based
instance segmentation tasks, and is distributed as a standalone
executable for Windows and Linux that requires no Python installation.

\section{Statement of Need}\label{statement-of-need}

State-of-the-art object detection and segmentation models have become
accessible to the broader research community through frameworks such as
Ultralytics YOLO (\citeproc{ref-Jocher_Ultralytics_YOLO_2023}{Jocher \&
Qiu, 2024}), yet the practical barrier to using these tools remains high
for domain experts without programming backgrounds. Engineers and
materials scientists characterizing defects in manufactured parts have
long relied on classical image-processing methods such as thresholding
and morphological operations (\citeproc{ref-landstrom2012}{Landström \&
Thurley, 2012}). Training a deep learning model today instead requires
Python proficiency, familiarity with dataset formats, and knowledge of
training configuration that many lack. More broadly, biologists, medical
researchers, and other domain experts with labeled or unlabeled image
data face the same barrier, that is, existing options either require
programming skill or process data on external servers, which is often
incompatible with data-governance requirements for sensitive,
proprietary, or patient-related research. YOLOEZ was developed to
address this gap, allowing a researcher with image data and domain
knowledge to train and deploy a state-of-the-art detection or
segmentation model without writing any code, on their own hardware.

\section{State of the Field}\label{state-of-the-field}

The tools most relevant to YOLOEZ fall into four categories, summarized
in Table 1.

\textbf{Annotation-only tools:} CVAT (\citeproc{ref-cvat2022}{CVAT.ai
Corporation, 2023}) and LabelImg
(\citeproc{ref-tzutalin2015labelimg}{Tzutalin, 2015}) support
YOLO-format label exporting but offer no model training; LabelImg is
limited to bounding boxes and has been archived since 2024. LabelMe
(\citeproc{ref-wada2024labelme}{Wada, 2021}) also offers no model
training and supports polygon annotation, but its open-source version
exports to VOC or COCO format rather than YOLO directly. CVAT and
LabelMe can run pretrained models to assist annotation, but neither
trains models. Label Studio (\citeproc{ref-labelstudio2020}{Tkachenko et
al., 2020}) can connect to a separately hosted machine learning backend
for pre-annotation and, for some models, retraining, but requires a
running server.

\textbf{Cloud platforms:} Roboflow
(\citeproc{ref-dwyer2026roboflow}{{Dwyer et al.}, 2026}) and Ultralytics
Platform (formerly Ultralytics HUB)
(\citeproc{ref-ultralyticshub}{Ultralytics, 2026}) offer end-to-end
pipelines but require an account and process data on external servers.
As of December 2026, Roboflow's free tier supports private projects (new
projects default to public) and allows model weight download for
supported models. Roboflow's open-source Inference framework can run
trained models on the user's own hardware, but this requires installing
and configuring an inference server (typically through Docker and a
command-line tool, or a native desktop app on Windows and macOS) and
writing code to query it, so it demands considerable technical
knowledge. Only inference can be self-hosted this way; outside custom
Enterprise deployments, labeling and training are performed on
Roboflow's servers.

\textbf{Browser-based tools:} Google Teachable Machine
(\citeproc{ref-teachablemachine}{Google, 2019}) trains models
client-side, so data stays on the user's device, but supports only
whole-image, audio, or pose classification, not object localization or
segmentation. Microsoft Custom Vision
(\citeproc{ref-customvision}{Microsoft, 2019}) processes data on Azure
servers; Microsoft has announced its retirement, recommending that
customers plan their transition by September 2026 ahead of full shutdown
in September 2028.

\textbf{CLI and scripting tools:} The Ultralytics Python package and CLI
(\citeproc{ref-Jocher_Ultralytics_YOLO_2023}{Jocher \& Qiu, 2024})
provide complete control without writing Python code, but still require
comfort with package installation and manual dataset preparation.

\begin{longtable}[]{@{}
  >{\raggedright\arraybackslash}p{(\linewidth - 12\tabcolsep) * \real{0.2596}}
  >{\raggedright\arraybackslash}p{(\linewidth - 12\tabcolsep) * \real{0.1635}}
  >{\raggedright\arraybackslash}p{(\linewidth - 12\tabcolsep) * \real{0.1058}}
  >{\raggedright\arraybackslash}p{(\linewidth - 12\tabcolsep) * \real{0.1058}}
  >{\raggedright\arraybackslash}p{(\linewidth - 12\tabcolsep) * \real{0.1058}}
  >{\raggedright\arraybackslash}p{(\linewidth - 12\tabcolsep) * \real{0.1058}}
  >{\raggedright\arraybackslash}p{(\linewidth - 12\tabcolsep) * \real{0.1058}}@{}}
\caption{Comparison of tools relevant to YOLOEZ. ``Assist'' means
pretrained models can be run only to pre-annotate data; ``External''
means the capability requires a separately hosted machine learning
backend. \label{tab:comparison}}\tabularnewline
\toprule\noalign{}
\begin{minipage}[b]{\linewidth}\raggedright
Tool
\end{minipage} & \begin{minipage}[b]{\linewidth}\raggedright
Local
\end{minipage} & \begin{minipage}[b]{\linewidth}\raggedright
No-code
\end{minipage} & \begin{minipage}[b]{\linewidth}\raggedright
Label
\end{minipage} & \begin{minipage}[b]{\linewidth}\raggedright
Train
\end{minipage} & \begin{minipage}[b]{\linewidth}\raggedright
Infer
\end{minipage} & \begin{minipage}[b]{\linewidth}\raggedright
Segment
\end{minipage} \\
\midrule\noalign{}
\endfirsthead
\toprule\noalign{}
\begin{minipage}[b]{\linewidth}\raggedright
Tool
\end{minipage} & \begin{minipage}[b]{\linewidth}\raggedright
Local
\end{minipage} & \begin{minipage}[b]{\linewidth}\raggedright
No-code
\end{minipage} & \begin{minipage}[b]{\linewidth}\raggedright
Label
\end{minipage} & \begin{minipage}[b]{\linewidth}\raggedright
Train
\end{minipage} & \begin{minipage}[b]{\linewidth}\raggedright
Infer
\end{minipage} & \begin{minipage}[b]{\linewidth}\raggedright
Segment
\end{minipage} \\
\midrule\noalign{}
\endhead
\bottomrule\noalign{}
\endlastfoot
CVAT & Yes & Yes & Yes & No & Assist & Yes \\
LabelImg & Yes & Yes & Yes & No & No & No \\
Label Studio & Self-hosted & Yes & Yes & External & External & Yes \\
Roboflow & Infer only & Yes & Yes & Yes & Yes & Yes \\
Ultralytics Platform & No & Yes & Yes & Yes & Yes & Yes \\
Teachable Machine & Yes & Yes & Yes & Yes & Yes & No \\
Custom Vision & Infer only & Yes & Yes & Yes & Yes & No \\
Ultralytics CLI & Yes & No & No & Yes & Yes & Yes \\
\textbf{YOLOEZ} & \textbf{Yes} & \textbf{Yes} & \textbf{Yes} &
\textbf{Yes} & \textbf{Yes} & \textbf{Yes} \\
\end{longtable}

CVAT and Label Studio are server-based web applications; adding a local,
no-code training workflow would mean reworking their client-server
architecture. LabelMe's lightweight desktop design is architecturally
closer to YOLOEZ but has no infrastructure for managing training runs.
To our knowledge, before YOLOEZ, no existing tool combines a fully
local, no-code, end-to-end labeling, training, and inference workflow
with segmentation support.

\section{Software Design}\label{software-design}

\begin{figure}
\centering
\pandocbounded{\includegraphics[keepaspectratio,alt={Architecture and division of responsibility between the three workflows, YOLOEZ's own code (dashed box), and the external libraries it builds on.}]{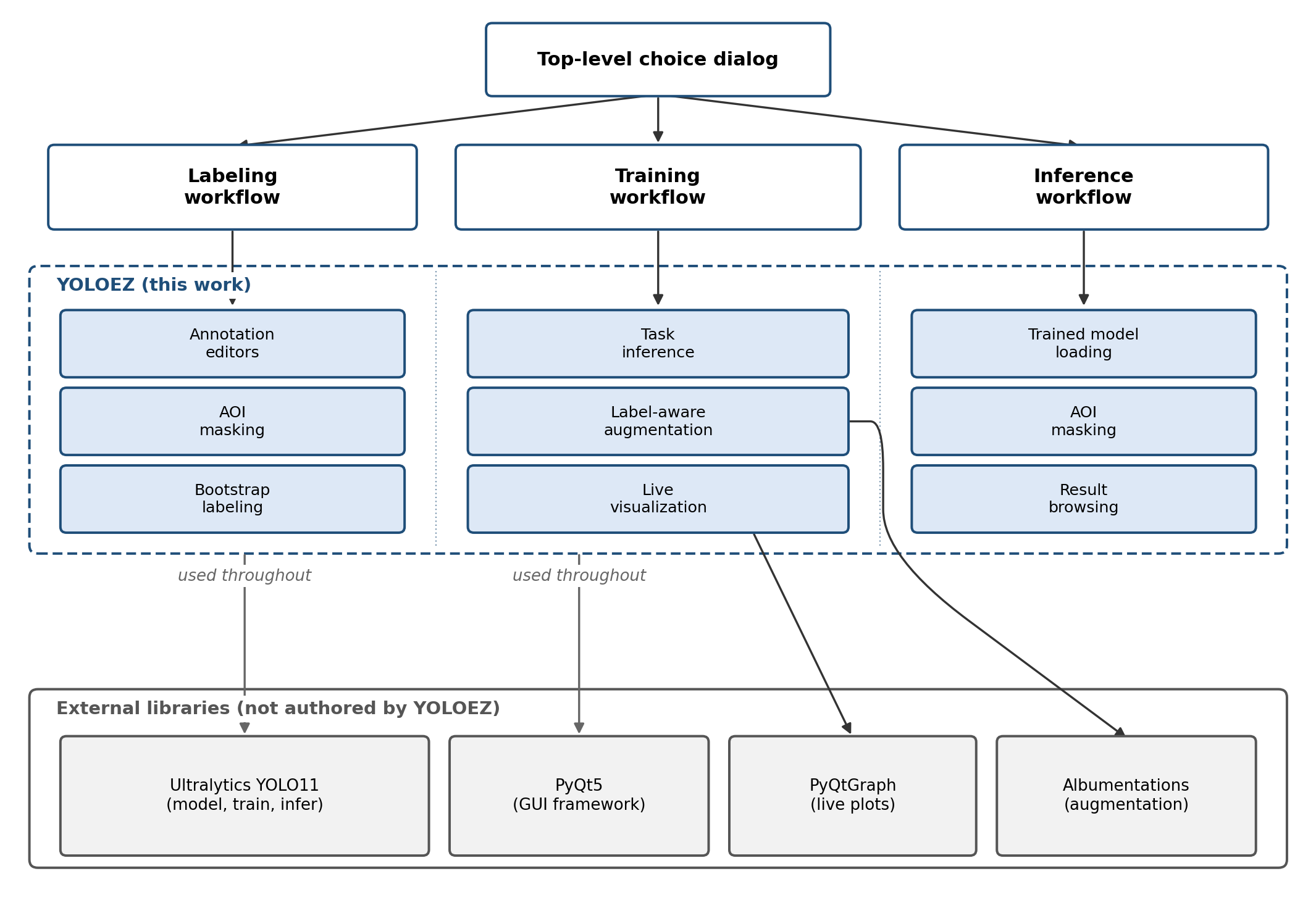}}
\caption{Architecture and division of responsibility between the three
workflows, YOLOEZ's own code (dashed box), and the external libraries it
builds on.\label{fig:main}}
\end{figure}

YOLOEZ is organized around three independent workflows, each implemented
as a separate package and accessible through a top-level choice dialog
(\autoref{fig:main}).

Ultralytics supplies the model definitions and the training and
inference routines; the remaining functionality is implemented in
YOLOEZ: augmentation with coordinate-consistent label transforms,
area-of-interest masking, bootstrap labeling, the interactive annotation
editors, automatic task inference, live training visualization, and
result browsing. YOLOEZ is distributed as standalone Windows and Linux
executables built with PyInstaller, and can also be built and run
directly from source.

\begin{figure}
\centering
\pandocbounded{\includegraphics[keepaspectratio,alt={The labeling workflow's bounding-box editor.}]{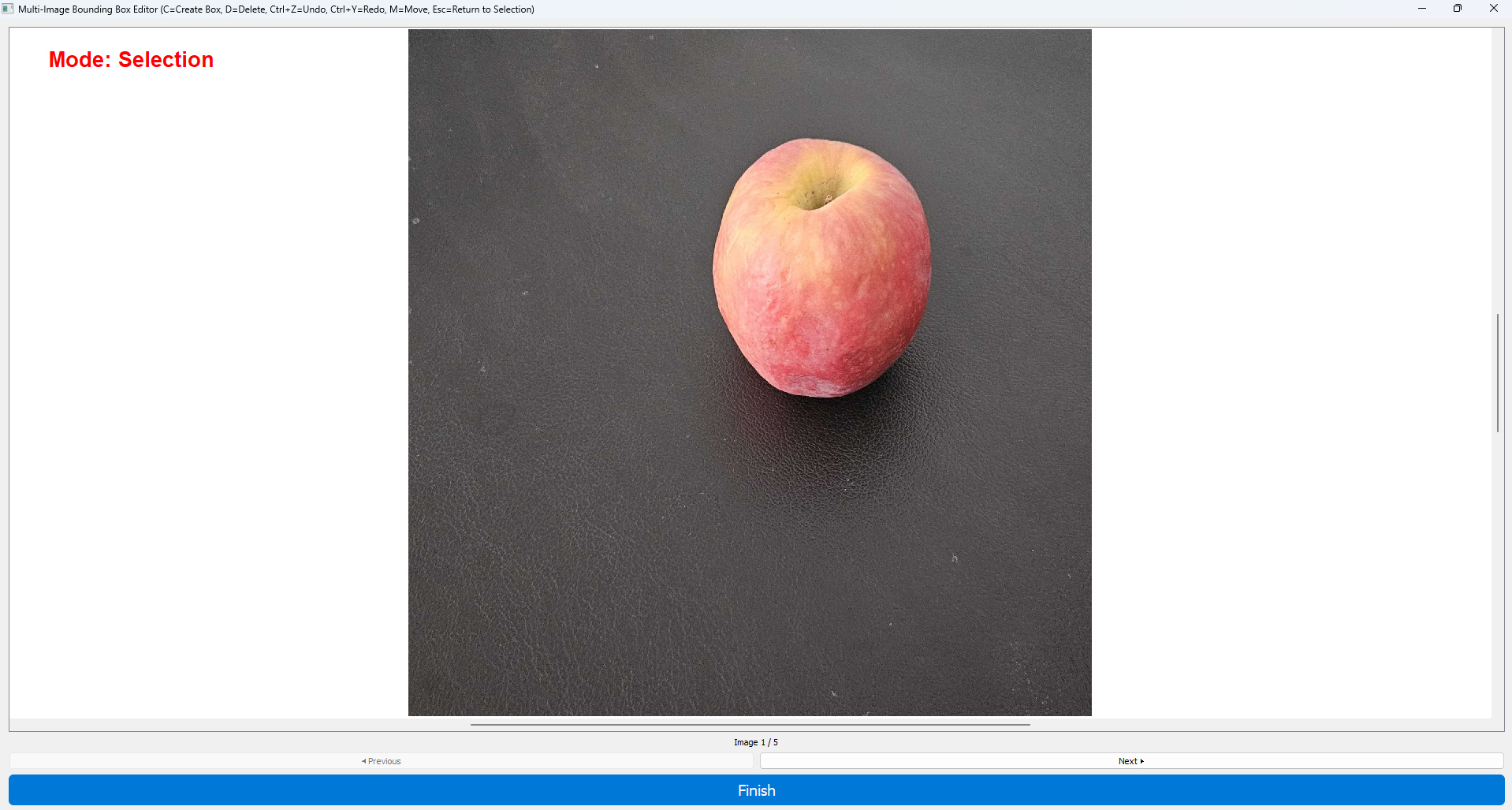}}
\caption{The labeling workflow's bounding-box
editor.\label{fig:labeling}}
\end{figure}

\begin{figure}
\centering
\pandocbounded{\includegraphics[keepaspectratio,alt={The labeling workflow's polygon contour editor, used for instance segmentation tasks.}]{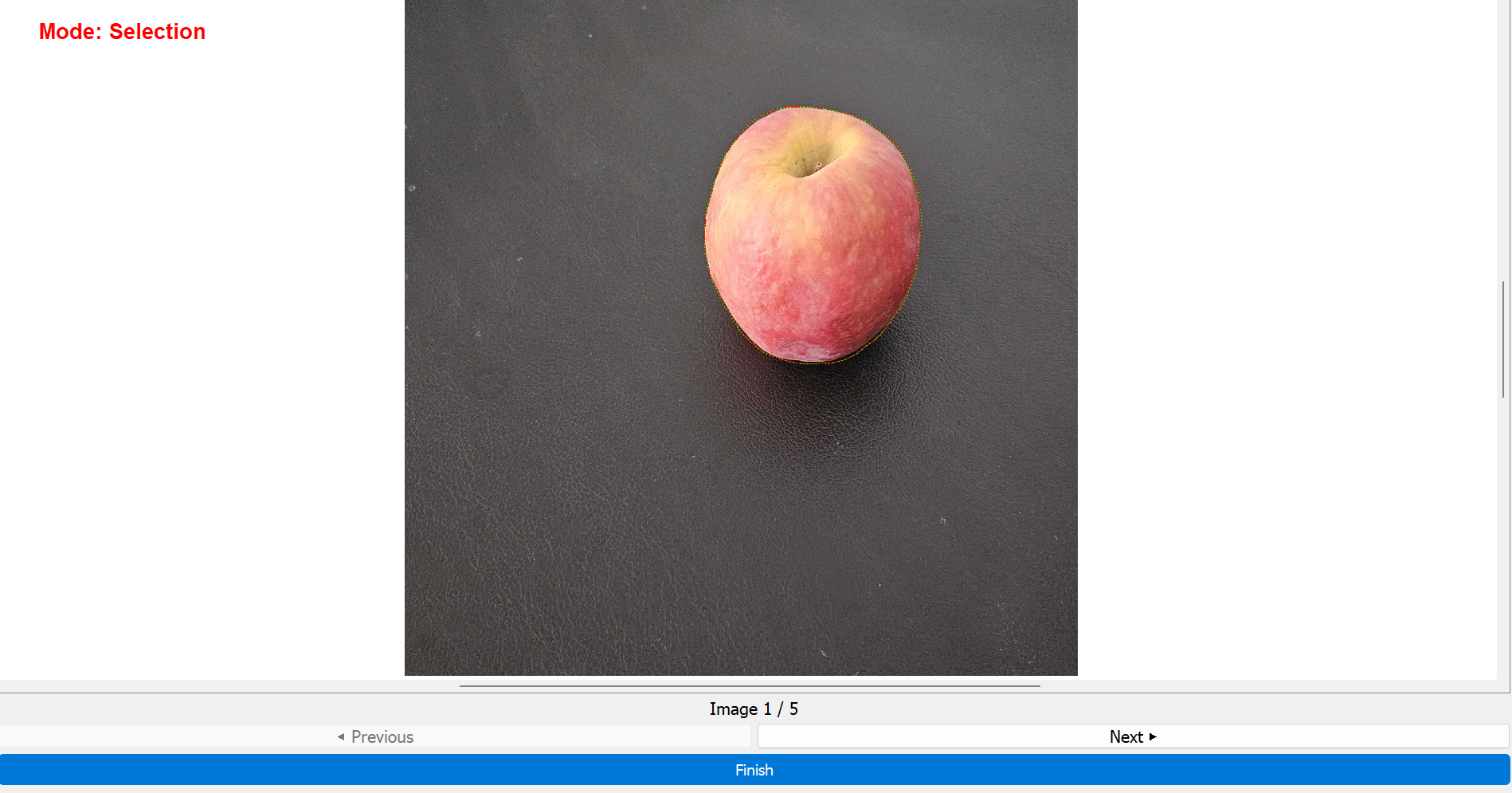}}
\caption{The labeling workflow's polygon contour editor, used for
instance segmentation tasks.\label{fig:segmentation}}
\end{figure}

\textbf{Labeling workflow:} Users select a folder of images and
optionally provide a pre-trained YOLO model for bootstrap labeling,
where the model generates an initial set of labels that the user then
corrects rather than creating them all from scratch. An area-of-interest
(AOI) mask, drawn as a polygon, blacks out irrelevant image regions
before annotation begins, reducing the labeling burden for images with
many instances of the object of interest; masked images are then used
like any other image throughout training, with no special handling of
the blacked-out regions. Users then refine bounding boxes or polygon
contours in interactive editors (\autoref{fig:labeling} and
\autoref{fig:segmentation}), with undo/redo, lasso selection, and zoom.
Labels are saved in YOLO format, with labeled images included, as a
training-ready dataset.

\begin{figure}
\centering
\pandocbounded{\includegraphics[keepaspectratio,alt={The training live metrics panel.}]{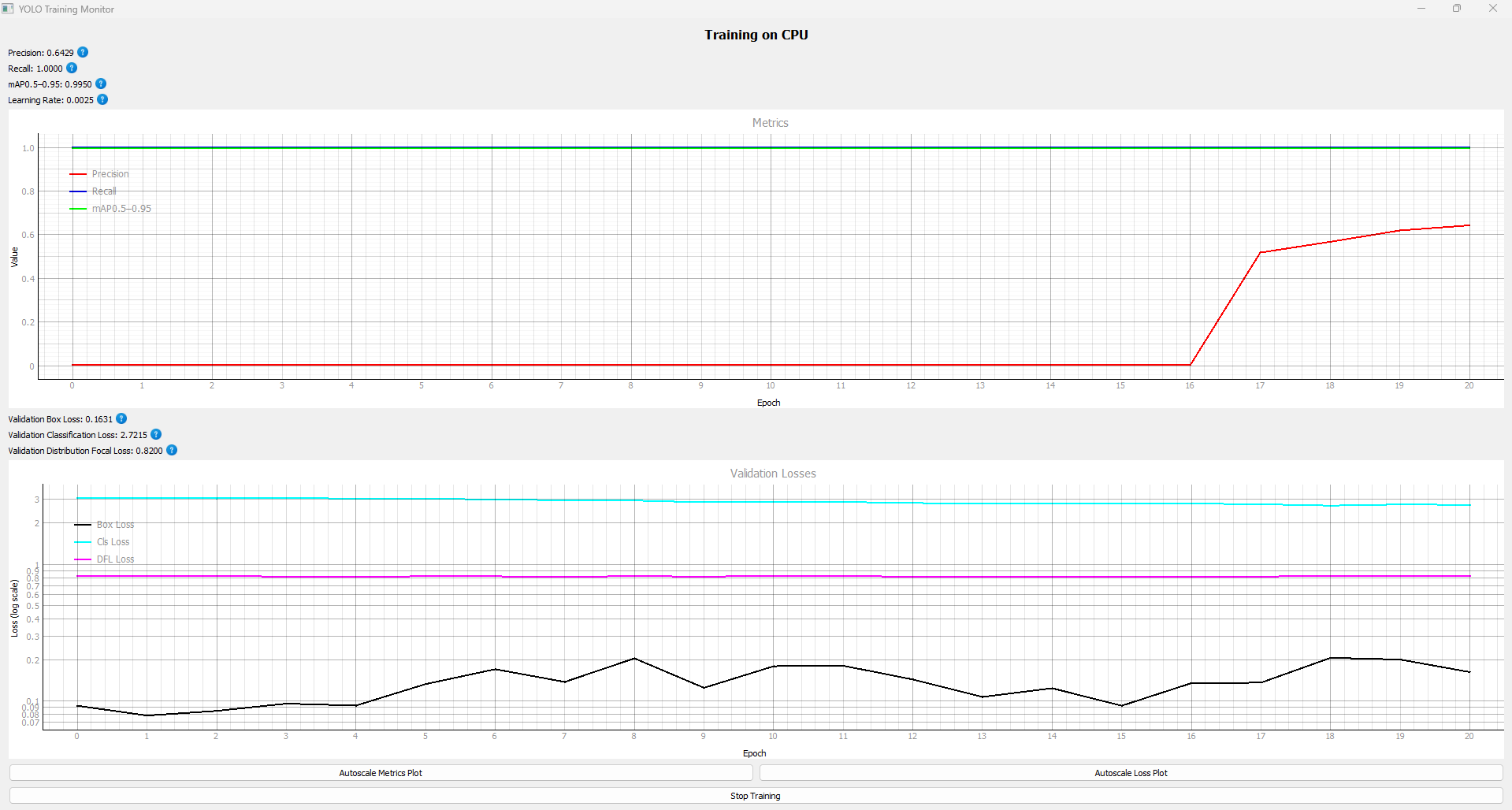}}
\caption{The training live metrics panel.\label{fig:training}}
\end{figure}

\textbf{Training workflow:} Users select a labeled dataset, choose a
model size (nano through extra-large), configure data augmentation via
checkboxes, and set a train/validation split. The dataset task type
(detection or segmentation) is automatically inferred from label file
structure, and malformed or inconsistent label files are rejected with
an error dialog. Each run starts from Ultralytics' pre-trained YOLO11
checkpoint for the chosen model size and task, and is executed via the
Ultralytics application programming interface (API)
(\citeproc{ref-Jocher_Ultralytics_YOLO_2023}{Jocher \& Qiu, 2024}) in a
background thread, using a GPU automatically if one is available and
otherwise the CPU, with live loss and metric plots rendered using
PyQtGraph (\citeproc{ref-pyqtgraph}{PyQtGraph Developers, 2026})
(\autoref{fig:training}). Augmentation uses the Albumentations library
(\citeproc{ref-buslaev2020}{Buslaev et al., 2020}), with coordinate
transforms applied consistently to both images and their labels.

\begin{figure}
\centering
\pandocbounded{\includegraphics[keepaspectratio,alt={The inference workflow's result viewer; the confidence score shown comes from a toy five-image training set and is not a performance benchmark.}]{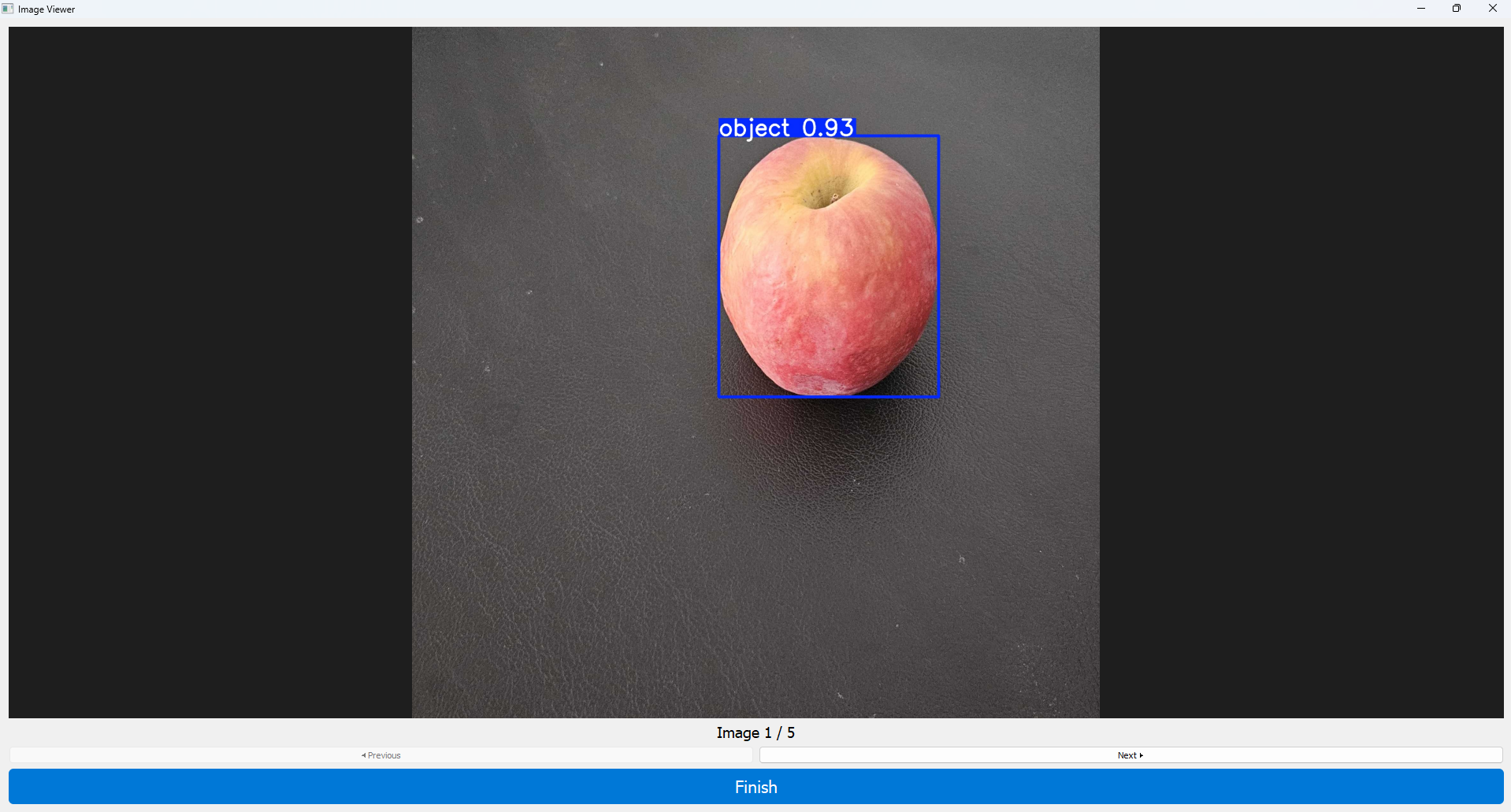}}
\caption{The inference workflow's result viewer; the confidence score
shown comes from a toy five-image training set and is not a performance
benchmark.\label{fig:inference}}
\end{figure}

\textbf{Inference workflow:} Users load a trained \texttt{.pt} model and
a folder of images, optionally apply an AOI mask, and run inference;
annotated images and JSON (JavaScript Object Notation) files recording
each source image are saved to a new folder per run and opened in a
built-in viewer (\autoref{fig:inference}).

\subsection{Design decisions}\label{design-decisions}

The design of YOLOEZ reflects deliberate trade-offs in favor of
accessibility over flexibility, each motivated by the target audience of
non-programmers.

\textbf{Pre-trained architectures only.} YOLOEZ restricts users to the
standard Ultralytics YOLO11 model family (nano through extra-large) and
does not expose custom architecture definition, which would require an
understanding of layer types and GPU memory constraints.

\textbf{Open-ended training.} Rather than asking for an epoch count,
YOLOEZ trains until the user stops it and keeps the best checkpoint.
With no fixed run length, it replaces Ultralytics' epoch-based
learning-rate schedule with one that halves the rate when validation
stops improving.

\textbf{No remote training.} YOLOEZ runs training only on the local
machine and does not support submitting jobs to a remote GPU server.
Configuring SSH (Secure Shell) credentials, remote paths, and job
schedulers would add considerable interface complexity for a capability
most target users do not need.

\textbf{Restricted input file types.} Accepted image formats are limited
to JPEG, PNG, BMP, and TIFF. This excludes some scientific formats but
keeps the label-train-infer pipeline free of format-specific edge cases
that would be opaque to non-programmers.

\section{Research Impact Statement}\label{research-impact-statement}

YOLOEZ was developed at Purdue University and has been applied in
structural health monitoring research. A study by the present authors
used YOLOEZ to train a YOLO11 segmentation model, from only 20 labeled
images, to detect micro-scale cracks in scanning electron microscope
images of additively manufactured tungsten, achieving results
competitive with a classical morphological baseline tuned across 780
parameter combinations (\citeproc{ref-holm2026smasis}{Holm et al.,
2026}).

Use has since extended beyond the authors. Release builds have been
downloaded more than 100 times, and researchers in other Purdue research
groups have filed bug reports and feature requests on the public issue
tracker, including a report that led to a correction in how training
data are augmented and a request to compare predicted segmentation masks
against reference masks during inference.

\section{Open-Source Software
Practices}\label{open-source-software-practices}

YOLOEZ (v0.8.0) follows established open-source practices: a pytest
(\citeproc{ref-pytest}{{pytest-dev Team}, 2026a}) and pytest-qt
(\citeproc{ref-pytestqt}{{pytest-dev Team}, 2026b}) suite reaching 85\%
code coverage exercises all three workflows against a synthetic dataset
in headless mode, and continuous integration runs on Ubuntu and Windows
via GitHub Actions, enforcing Black formatting on every push. The
repository includes CONTRIBUTING.md, CODE\_OF\_CONDUCT.md, and a labeled
issue tracker. The software has been under public development since
August 2025, with eight public releases, and is licensed under AGPL-3.0,
matching the license of the Ultralytics YOLO dependency it builds on.

\section{AI Usage Disclosure}\label{ai-usage-disclosure}

Generative AI tools were used in three areas of this work:

\begin{itemize}
\item
  \textbf{Code:} GitHub Copilot (version 1.24.0) was used for inline
  code completion assistance during software development. Claude
  (Anthropic; Claude Sonnet 5 and Claude Opus 5.5) was additionally used
  for a pre-release code review and the resulting bug fixes and
  refactoring, for writing a substantial part of the automated test
  suite, and for continuous integration workflow configuration. All
  generated code was reviewed, tested, and validated by the authors
  before inclusion.
\item
  \textbf{Paper and documentation:} Claude was used to assist with
  drafting paper text, writing source code docstrings, and drafting
  repository documentation. All AI-assisted text was reviewed and edited
  by the authors.
\item
  \textbf{Repository management:} Claude was used to draft GitHub issues
  and pull request descriptions, prepare commit messages, and carry out
  routine repository operations such as branch merges. All such actions
  were directed and approved by the authors.
\end{itemize}

The authors made all core design decisions, defined the problem framing
and architecture, and reviewed, edited, and validated all AI-assisted
outputs. The authors remain fully responsible for the accuracy,
originality, licensing, and ethical and legal compliance of the
submitted work.

\section{Acknowledgements}\label{acknowledgements}

Development was supported by Purdue University. The authors thank the
Ultralytics team for their open-source YOLO11 implementation.

Guang Lin gratefully acknowledges the support from DARPA MATHBAC program
under grant number: HR0011-26-3-E152, the National Science Foundation
(DMS-2533878, DMS-2053746, DMS-2134209, ECCS-2328241, CBET-2347401, and
OAC-2311848), and U.S. Department of Energy (DOE) Office of Science
Advanced Scientific Computing Research program under the ``Uncertainty
Quantification for Multifidelity Operator Learning (MOLUcQ)'' project
(Project No.~81739), DE-SC0023161, the SciDAC LEADS Institute, and
DOE--Fusion Energy Science, under grant number: DE-SC0024583.

This material is based upon work supported by the Air Force Office of
Scientific Research under award number FA9550-25-C-B010 in the amount of
\$139,700.

The funders had no role in the design of the software, the preparation
of the paper, or the decision to publish.

\section{Conflicts of Interest}\label{conflicts-of-interest}

The authors declare no conflicts of interest.

\section*{References}\label{references}
\addcontentsline{toc}{section}{References}

\protect\phantomsection\label{refs}

\end{document}